\documentclass[10pt,twocolumn,letterpaper]{article}
\usepackage[pagenumbers]{cvpr}

\usepackage{cuted} %

\usepackage{currfile} %

\usepackage{caption} %

\usepackage{accsupp}
\newlength{\NeuMarkAsc}
\newcommand{\NeuAvatarMark}{\mbox{\settoheight{\NeuMarkAsc}{d}%
  \BeginAccSupp{method=plain,ActualText=NeuAvatar}%
  \raisebox{-0.1387\NeuMarkAsc}{\includegraphics[height=1.2887\NeuMarkAsc]{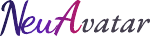}}%
  \EndAccSupp{}}}

\AtBeginDocument{%
  \setlength{\abovedisplayskip}{5pt plus 2pt minus 2pt}\setlength{\belowdisplayskip}{5pt plus 2pt minus 2pt}%
  \setlength{\abovedisplayshortskip}{2pt plus 2pt}\setlength{\belowdisplayshortskip}{4pt plus 2pt minus 2pt}}
\makeatletter%
\def\cvprsection{\@startsection{section}{1}{\z@}{-7pt plus -2pt minus -1pt}{4pt}{\large\bf}}
\def\cvprsubsection{\@startsection{subsection}{2}{\z@}{-6pt plus -2pt minus -1pt}{3pt}{\elvbf}}
\makeatother

\usepackage{adjustbox}
\colorlet{riskblue}{black}
\DeclareRobustCommand{\risk}[1]{\textcolor{riskblue}{#1}}
\definecolor{cvprblue}{rgb}{0.21,0.49,0.74}
\usepackage[pagebackref,breaklinks,colorlinks,allcolors=cvprblue]{hyperref}

\title{Single-Image Avatars as Neural Dynamical Systems}

\author{Haoran Wei\quad Wencheng Han\quad Wenlei Liu\quad Yazhe Tang\quad Jianbing Shen\\
{\small SKL-IOTSC, University of Macau\quad{\tt haoran.wei1998@gmail.com}}}

\makeatletter\patchcmd{\@maketitle}{\vspace*{12pt}}{\vspace*{5.1pt}}{}{}\makeatother
\makeatletter\patchcmd{\@maketitle}{\vskip .375in}{\vskip 20pt}{}{}\makeatother

\begin{document}
\maketitle
\setlength{\stripsep}{13pt}
\begin{strip}
\vspace*{-42pt}
\centering
\includegraphics[width=\textwidth]{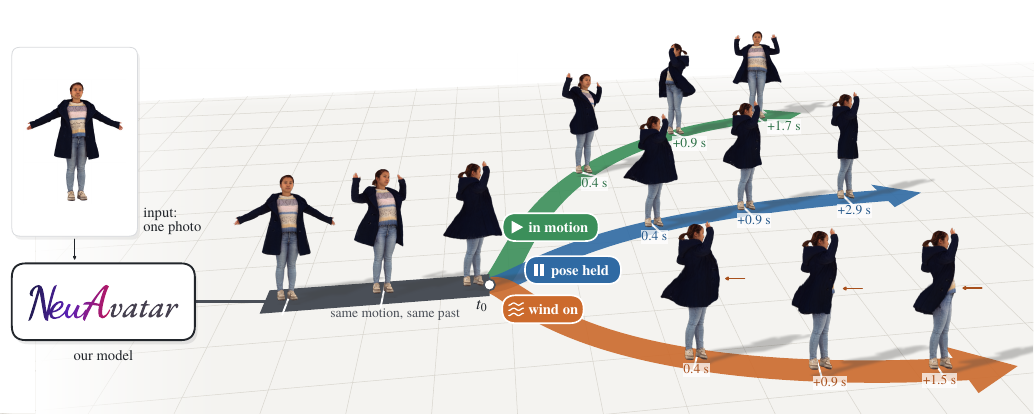}
\captionsetup{hypcap=false,skip=5pt}
\captionof{figure}{We propose NeuAvatar, which recasts feed-forward dynamic avatars as neural dynamical simulation: an avatar created from a single image maintains its own state and advances it recursively, so that its clothing evolves continuously under body motion and external forces rather than being predicted by motion-conditioned regression. From one input photo (left), the avatar follows a motion up to time $t_0$; from that same state, it is then rolled out along three futures: the motion continues (green), the pose is held and the clothing swings on before settling (blue), and wind is applied while the pose is held (orange).}
\captionsetup{hypcap=true}
\label{fig:\currfilebase}%
\end{strip}

\begin{abstract}
Creating believable 3D avatars from a single image requires not only faithful appearance but also clothing that moves naturally and responds to its surroundings. Even under identical body motion, clothing can evolve differently depending on its current state and external forces, making motion-conditioned prediction alone insufficient. We propose \NeuAvatarMark{}, %
which reformulates avatar dynamics from motion regression as neural dynamical simulation. Specifically, we recast feed-forward avatars as neural dynamical systems with evolving states. This state representation enables cross-identity appearance generation and shared dynamics learning, supporting continuous rollout of personalized avatars without per-subject optimization. Crucially, this learned dynamical system accommodates new external forces by learning only their incremental effect on the state, without relearning base dynamics or appearance generation. Experiments demonstrate natural responses to body motion and to external forces such as wind introduced after base dynamics training, supporting neural dynamical simulation as a paradigm that unifies feed-forward avatar creation with extensibility to new external forces.
Project page: \href{https://wei-haoran.github.io/NeuAvatar/}{wei-haoran.github.io/NeuAvatar}
\end{abstract}

\section{Introduction}
\label{sec:intro}

Creating a drivable 3D avatar from a single photo promises to make personalized virtual interaction, remote communication, and digital content creation more widely accessible. However, reconstructing what a person ``looks like'' is only the first step toward creating a believable avatar; equally important are how it moves and how it responds to its surroundings. Clothing lags behind body motion, keeps swinging after the body stops abruptly, and is lifted by the wind when the body is still. These behaviors cannot be determined by the current body pose and its motion history alone: under the same body motion, clothing can still be in different shapes and motion states because of different body states or differing external influences. A lively avatar should therefore have two capabilities at once: it should be as easy to create as a single-image reconstruction, and it should evolve over time like a dynamical system.

Existing methods usually treat these two capabilities separately. Feed-forward avatar methods can reconstruct unseen subjects without per-subject optimization, and their animation relies mainly on skeletal driving or on deformation prediction conditioned on body pose and motion history. Among them, motion-conditioned methods can capture how clothing changes with body motion, but they usually do not explicitly maintain a dynamic state of the clothing itself, nor do they treat environmental influences as an independent driving input. Consequently, predicting clothing deformation under a given body motion is not equivalent to describing the continuous evolution of clothing from its current state under the joint action of body motion and external forces. Another line of methods advances the clothing state through physical simulation or learned dynamics, but these methods often require pre-built garment assets or rely on subject-specific geometry reconstruction and parameter fitting, and cannot yet directly provide the complete process of creating a new subject from a single photo. The key challenge, therefore, is to combine cross-subject, single-image feed-forward creation with state evolution that can be driven jointly by body motion and external forces.

Our key insight is that a feed-forward avatar can itself become a neural dynamics simulator. We thereby shift the modeling paradigm of feed-forward avatars from deformation or appearance regression conditioned on body pose and motion history to the dynamical evolution of the avatar itself. What is created feed-forward is no longer merely a queryable appearance model, but a dynamical system that has its own state and follows shared evolution rules.
Inspired by the equations of motion in mechanics, we take the subject and clothing information provided by the photo as a fixed individual condition, describe the current shape and motion with a dynamic state, and regard body motion and external influences as the drives that push the state forward. Given the individual condition and the drive of the current step, a transition model shared across subjects computes the next state from the current state, without any additional motion-history sequence as input; an appearance generation model then generates the appearance from the individual condition and the shape information in the state.
A new subject needs to be created feed-forward only once; its subsequent animation is then produced by state recursion, without per-subject fitting of the dynamics.

To this end, we propose NeuAvatar, which recasts the modeling paradigm of feed-forward dynamic avatars from motion-conditioned deformation regression into neural dynamical simulation. Its core is a subject-agnostic dynamic state that is maintained within the avatar. This state is both the object of the dynamics recursion and the basis for appearance generation. A single photo provides the subject-specific condition, whereas state evolution and appearance generation are carried out by models shared across subjects. We thus retain the way feed-forward methods create avatars without per-subject optimization, while extending the basis on which animation is generated from body-motion conditions to the avatar's own continuously evolving state.

This paradigm also provides a natural way to extend the avatar to new external forces. An external influence enters the unified state update as an additional displacement correction, without having to relearn the mapping from input to dynamic appearance for each kind of influence. We validate this extension with wind: the base dynamics is first trained on wind-free data; then, keeping it and the appearance generation network frozen, we learn only a lightweight external-force interface, which suffices for the avatar to produce the corresponding force response; after the wind stops, the system still proceeds from its current state, and the same frozen dynamics generates the swing-back and settling. This shows that learning how a new influence enters the system does not necessarily require relearning the evolution laws the system already has: what is extended is the way the system is driven, and what is reused is the state representation, the dynamics, and the appearance generation capability.

In summary, our contributions are as follows:
\begin{itemize}
\item We propose NeuAvatar, which recasts feed-forward dynamic avatars from motion-conditioned deformation regression into neural dynamical simulation, turning an avatar created from a single image into a dynamical system that recursively advances its own state under body motion and external forces.
\item We introduce a subject-agnostic state representation that serves both as the object of the dynamics recursion and as the basis for appearance generation, so that models shared across subjects support personalized avatar creation and simulation without per-subject optimization.
\item We show that a new external force can be added by learning only its incremental effect on the state: for wind, unseen in base dynamics training, a 5.3k-parameter external-force interface suffices, while the dynamics and appearance generation stay frozen.
\end{itemize}

\section{Related Work}
\label{sec:related}

\noindent\textbf{Feed-forward human avatars.}
Single-image human reconstruction has moved from implicit-function regression~\cite{saito2019pifu,saito2020pifuhd,xiu2022icon}, normal integration~\cite{xiu2023econ} and animation-ready reconstruction~\cite{huang2020arch,he2021archpp} to large reconstruction models~\cite{hong2024lrm}, which now output an animatable 3D Gaussian avatar in one pass, without per-subject optimization~\cite{zhuang2025idol,qiu2025lhm,qiu2025lhmpp}. These avatars are animated by skinning to a body model~\cite{loper2015smpl,pavlakos2019smplx}, so clothing follows the skeleton and has no dynamics of its own. We keep feed-forward creation but change what is created: a system with its own state, rather than a canonical appearance to be re-posed.

\noindent\textbf{Image-to-video animation.}
Video generators animate a single image following a driving motion~\cite{hu2024animateanyone,xu2024magicanimate} or physical forces such as wind~\cite{gillman2025force}, but output 2D videos without an explicit state; we create a 3D avatar whose clothing evolves from its own state.

\noindent\textbf{Motion-conditioned clothing deformation.}
Avatars learned from scans or videos model skinning and non-rigid deformation~\cite{chen2021snarf,weng2022humannerf,qian20243dgsavatar} and pose-dependent deformation or appearance~\cite{saito2021scanimate,ma2021pop,li2024animatablegaussians,gaussianavatar}. Motion-dependent dynamics are learned per subject~\cite{habermann2021ddc} or from pose sequences and motion context~\cite{chen2024dyco,gast}, and DynaAvatar~\cite{kwon2026dynaavatar} brings motion-conditioned cloth dynamics to the single-image, zero-shot setting. Autoregressive avatars propagate a clothing state from the previous frame~\cite{xiong2026dsar} but are fitted per subject. The others regress deformation from body pose and, for some, its motion history; none keeps a clothing state shared across subjects and created from one photo, and none takes external influences as a driving input.

\noindent\textbf{Physics-based and learned cloth dynamics.}
Simulation advances an explicit garment state under body motion and external forces; neural simulators learn such updates from data~\cite{sanchez2020learning,pfaff2021learning}. HOOD~\cite{grigorev2023hood} generalizes across garments, but it and other learned garment models~\cite{santesteban2019learning,zhang2022motion,bertiche2022neural,santesteban2022snug} operate on pre-built garment meshes. Physics-based avatars set up a simulator per subject or garment from captured data~\cite{xiang2022dressing,zheng2024physavatar,rong2025gaussiangarments,lee2025mpmavatar}, and \mbox{Dress-1-to-3}~\cite{li2025dress1to3} recovers simulation-ready garments from one image. \mbox{NeuAvatar} adopts their state-evolution view, but learns dynamics shared across subjects on a subject-agnostic state inferred from one photo, and admits a new force by learning only how it drives that state.

\section{Method}
\label{sec:method}

\begin{figure*}[t]
\centering
\includegraphics[width=170mm]{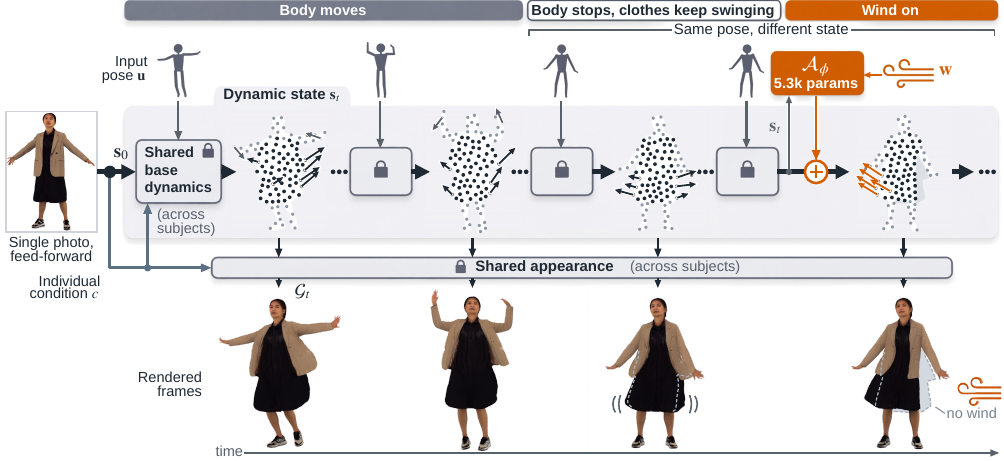}
\vspace{-1mm}
\caption{Overview of NeuAvatar. A single photo is turned once, feed-forward, into an individual condition $c$ and an initial state $\mathbf{s}_0$. At each step, the pose $\mathbf{u}$ drives the base dynamics, which advances the state $\mathbf{s}_t$ recursively, so that the clothing keeps evolving after the body stops; the appearance model generates 3D Gaussians $\mathcal{G}_t$ from $\mathbf{s}_t$ and $c$. Both models are shared across subjects, without per-subject optimization. External forces such as wind $\mathbf{w}$ enter only through the interface $\mathcal{A}_\phi$, which is trained while everything else stays frozen.}
\label{fig:overview}
\vspace{-1mm}
\end{figure*}

\subsection{Avatars as Neural Dynamical Systems}
\label{sec:formulation}

Existing single-image feed-forward dynamic avatars mainly rely on motion-conditioned deformation mappings, rather than modeling the avatar itself as a dynamical system that can evolve continuously under body motion and external influences.

To realize this paradigm shift, we propose NeuAvatar, which redefines the single-image feed-forward dynamic avatar as a controlled state-space system. Fig.~\ref{fig:overview} gives an overview of the system. %

The core of the system is a subject-agnostic dynamic state $\mathbf s_t$, whose representation must meet the requirements of both appearance generation and dynamical evolution. Appearance generation and dynamical evolution are therefore defined as an output map and a transition map on the same state: %
\begin{equation}
\begin{aligned}
\mathcal G_t
    &= \mathcal D(c,\mathbf s_t),\\
\mathbf s_{t+1}
    &= \mathcal T(
        \mathbf s_t,\mathbf u_{t+1},\mathbf w_{t+1};c
       ).
\end{aligned}
\label{eq:system}
\end{equation}
Here, $\mathcal D$ generates the 3D Gaussian appearance $\mathcal G_t$~\cite{kerbl20233d} in canonical space from the individual condition $c$ and the shape information in the state, and $\mathcal T$ advances the state under the drives based on the shape and motion information in the current state. $\mathbf u_{t+1}$ denotes the body-motion and gravity drive of this step, and $\mathbf w_{t+1}$ denotes an additional external drive.

Both $\mathcal D$ and $\mathcal T$ are shared across subjects, and the individual condition $c$ and the initial state $\mathbf s_0$ are determined feed-forward from a single photo, so that dynamic appearance generation and the response to drives both apply to new subjects without per-subject optimization. %

\subsection{Subject-Agnostic State Representation}
\label{sec:state}

The state must provide a current shape that can be combined with the individual appearance, as well as motion variables that can be used directly in the state update. Moreover, the same output map and transition map must handle the states of different subjects, so these variables should have a geometric meaning that is consistent across subjects, rather than relying on dynamic codes learned per subject. To this end, we construct the dynamic state as a set of explicit 3D points with fixed reference identities. %

For a new subject, we sample $N$ state points from the Gaussians of the reference appearance obtained by single-image feed-forward reconstruction, and denote their reference positions by $\mathbf x_{i,\mathrm{ref}}$, which together form the reference shape. %
The identity of each state point is its corresponding point in this reference appearance; $\mathbf x_{i,\mathrm{ref}}$ provides a fixed spatial tag for this identity. %
Each reference point is also associated with template coordinates $\bar{\mathbf x}_i$ on the SMPL-X template, which provide a common body reference for the points of different subjects without requiring their clothing to share the same reference geometry. %

On top of this fixed reference correspondence, the dynamic variables consist of the current position, velocity ($\mathbf v_{i,t}=\mathbf x_{i,t}-\mathbf x_{i,t-1}$), and acceleration: %
\begin{equation}
\mathbf s_t
=
\bigl\{
\bigl(
\underbrace{\mathbf x_{i,\mathrm{ref}}}_{\hbox to 0pt{\hss$\scriptstyle\text{reference-point identity}$\hss}};\hspace{20pt}%
\underbrace{
\mathbf x_{i,t},\,\mathbf v_{i,t},\,\mathbf a_{i,t}
}_{\text{dynamic variables}}
\bigr)
\bigr\}_{i=1}^{N}.
\label{eq:state}
\end{equation}
Here, the position provides the geometric information needed for appearance generation, while the motion variables are used to determine how the state changes under the drives. %
The positions at each time step are expressed in body-local coordinates, with the SMPL-X root rotation and translation removed (Appendix~\ref{app:condition}). %

The state points have no predefined input order, but each point keeps its correspondence to its own reference point. Hence, the state of a new subject can be instantiated directly from its reference appearance, while the shared networks always process the same kind of geometric and motion variables carrying reference identities.

\subsection{State-Conditioned Appearance Generation}
\label{sec:appearance}

To generate geometry that changes with the state, we do not follow the route of predicting dynamic residuals or per-point offsets on a reference representation~\cite{gaussianavatar,gast}; instead, we adopt a state-conditioned regeneration path that directly generates a complete 3D Gaussian representation from the current state. %

Regeneration requires both a basis for the individual appearance and a condition on the current shape. To this end, we feed the fixed individual condition $c$ together with the dynamic state $\mathbf s_t$ into the generator. Here, $c$ is given by the reference appearance features provided by the single-image reconstruction branch, which provide the basis for the subject's identity, texture, and clothing details, while $\mathbf s_t$ provides the geometric information of the current shape.

We use the single-image reconstruction network of LHM~\cite{qiu2025lhm} as the backbone and inject the state information into the Gaussian queries through gated cross-attention. The generation process is written as $\mathcal G_t=\mathcal D\big(c,\{(\mathbf x_{i,\mathrm{ref}},\mathbf x_{i,t})\}_{i=1}^{N}\big)$. $\mathcal D$ is conditioned on the body-local positions and outputs the Gaussians in canonical space; the target pose is applied only afterwards, by linear blend skinning (LBS). The fixed reference position $\mathbf x_{i,\mathrm{ref}}$ and the current position $\mathbf x_{i,t}$ of each state point are encoded jointly: the former identifies which part of the reference appearance the point corresponds to, and the latter describes where this part currently is, allowing the queries to associate the current geometry with the individual appearance. %

Since the sparse state points and the complete Gaussian representation serve different functions, we do not presuppose a one-to-one correspondence between them; instead, the Gaussian queries aggregate information from relevant state points through cross-attention, which accommodates the different state-point layouts of different subjects. The gate of this cross-attention controls how strongly the aggregated state information modulates the generator's features, so that the network generates new shapes according to the current state while still exploiting the original single-image appearance prior. %
We then follow the LBS and Gaussian rendering pipeline of LHM to obtain images under the target pose and viewpoint. %

\subsection{Structured State Transition}
\label{sec:dynamics}

The state transition must advance the clothing according to its current geometric and motion state, rather than merely regressing a new shape from the body pose. If the position at the next time step were predicted directly, the network would have to learn body following, inertia, restoration, and local coupling from data all at once, without explicit constraints on these effects. Inspired by discrete equations of motion, we organize one transition step into inertia, body following, and force corrections, and let networks shared across subjects predict the quantities in it that depend on the individual and the state. Without additional external forces, the base dynamics is written as
\begin{equation}
\begin{aligned}
\mathbf x_{i,t+1}
={}&
\mathbf x_{i,t}
+
(1-\alpha_{i,t})\,\mathbf v_{i,t}
+
\alpha_{i,t}\,\Delta\boldsymbol\ell_{i,t}
+
\boldsymbol\delta_{i,t},
\\
\boldsymbol\delta_{i,t}
={}&
\boldsymbol\delta^{\mathrm{body}}_{i,t}
+
\boldsymbol\delta^{\mathrm{rest}}_{i,t}
+
\boldsymbol\delta^{\mathrm{int}}_{i,t}.
\end{aligned}
\label{eq:base}
\end{equation}
Here,
$\mathbf v_{i,t}$ is the velocity of the state point, $\boldsymbol\ell_{i,t}$ is the skinned position of the reference shape under the pose of step $t$, and
$\Delta\boldsymbol\ell_{i,t}
=\boldsymbol\ell_{i,t+1}-\boldsymbol\ell_{i,t}$
is the skinning displacement caused by the body motion of this step. %
We denote by $\mathbf r_{i,t}=\mathbf x_{i,t}-\boldsymbol\ell_{i,t}$ the deformation residual relative to this baseline. The attachment degree $\alpha_{i,t}$ and the correction $\boldsymbol\delta_{i,t}$ are described below. %

\noindent\textbf{Inertia and attachment.}
The attachment degree $\alpha_{i,t}\in[0,1]$ expresses how strongly the local clothing is attached to the body and controls how strongly the state point follows changes in the body pose. In the transport part ${(1-\alpha_{i,t})\,\mathbf v_{i,t}}+{\alpha_{i,t}\,\Delta\boldsymbol\ell_{i,t}}$, $\alpha=1$ corresponds to fully following the skinning displacement of the reference shape, and $\alpha=0$ to keeping the point's own velocity; intermediate values interpolate between body following and inertia preservation, and at the same time control the decay of the motion relative to the body. The attachment degree is predicted by a shared attachment network from per-point static features and the current motion state (including velocity and acceleration). It also depends on a per-point looseness $\beta_i\in[0,1]$, a static attribute determined by the reference individual condition: smaller values correspond to tight-fitting regions and larger values to loose regions; we call points with $\beta_i\geq 0.1$ loose. The looseness is given by an offline-trained predictor and is kept fixed throughout (Appendices~\ref{app:condition} and~\ref{app:dynamics}). %

\noindent\textbf{Displacement correction.}
$\boldsymbol\delta_{i,t}$ represents the force effects beyond transport as a displacement increment and consists of three parts.
The body-driving term $\boldsymbol\delta^{\mathrm{body}}$ describes the additional excitation of the clothing by body motion; it does not directly read the clothing's own velocity and is constrained to zero when the body is static.
The restoring term $\boldsymbol\delta^{\mathrm{rest}}$ is constructed as the negative gradient of a potential energy with respect to the residual. The potential consists of a quadratic term centered at the reference shape and a learnable part: the former provides an explicit restoring baseline, while the latter allows the equilibrium shape to vary with individual attributes, the current pose, and the direction of gravity.
The internal-force term $\boldsymbol\delta^{\mathrm{int}}$ introduces elastic pull-back and viscous damping of relative motion between neighboring loose state points, so that local clothing changes coherently instead of each point responding independently. The specific form and numerical constraints of each term are given in Appendix~\ref{app:dynamics}. %

When the body stops, the skinning displacement and the body-driving term are zero, but inertia, restoration, and inter-point coupling can still keep the clothing evolving, without a separate set of deformation rules for after the stop. After the positions are updated, the velocity and acceleration are obtained by differencing, which completes the state recursion. Individual differences enter through the reference geometry and per-point features, while the dynamics networks themselves are shared across subjects. %

\subsection{Modular Extension to External Influences}
\label{sec:external}

Because different driving effects are modeled separately in the base dynamics and the superposition structure of forces is reflected in a unified state update, new external driving forces can be added directly on top of the trained base dynamics. Based on this structure, we freeze and reuse the base dynamics and train only a lightweight interface $\mathcal A_\phi$, with parameters $\phi$, that maps the external input to per-point displacement corrections, which suffices to introduce a new external drive. With the state representation and the way appearance is generated kept unchanged, this correction is added directly to the base update, extending Eq.~\eqref{eq:base} to %
\begin{align}
\mathbf x_{i,t+1}
={}&
{\underbrace{
\mathbf x_{i,t}
+
(1-\alpha_{i,t})\,\mathbf v_{i,t}
+
\alpha_{i,t}\,\Delta\boldsymbol\ell_{i,t}
+
\boldsymbol\delta_{i,t}
}_{\text{base dynamics}}}
+
\boldsymbol\delta^{\mathrm{ext}}_{i,t},
\nonumber\\
\boldsymbol\delta^{\mathrm{ext}}_{i,t}
={}&
\mathcal A_\phi
(\mathbf s_t,\mathbf w_{t+1};c)_i,
\quad
\mathcal A_\phi(\mathbf s_t,\mathbf 0;c)
\equiv \mathbf 0.
\label{eq:ext}
\end{align}
The base dynamics does not directly read $\mathbf w_{t+1}$, but the external force changes the geometric and motion variables in the state and thereby affects the subsequent restoration, damping, and local coupling. In this way, the interface is responsible only for applying the new excitation, while the evolution under the force is still computed by the shared state transition. %

\noindent\textbf{External-force interface for wind.}
We validate this extension with wind. The wind input is written as
${\mathbf w_{t+1}=q_{t+1}\mathbf d_{t+1}}$,
where $\mathbf d_{t+1}$ is a unit direction and $q_{t+1}\geq 0$ is the strength.
To describe how different clothing regions are affected differently by wind, the interface uses the looseness $\beta_i$ of Sec.~\ref{sec:dynamics}. %
The wind interface first predicts the per-point drive through a looseness-modulated mapping, $\tilde{\boldsymbol\delta}{}^{\mathrm{wind}}_{i,t}=\beta_i\,\mathcal F_\phi(\mathbf d_{t+1},q_{t+1};c)_i$, where $\mathcal F_\phi$ predicts its spatial distribution from the wind direction, the wind strength, and per-point conditions. %
In our implementation, the interface uses only the looseness obtained from the individual condition and the template coordinates %
$\bar{\mathbf x}_i$ associated with each point, and does not directly read appearance features. %

The downwind push decreases linearly with the deviation that the point already has along the wind direction, and vanishes when this deviation reaches a per-point predicted upper limit $\rho_i$ (Appendix~\ref{app:wind}): %
\begin{equation}
\boldsymbol\delta^{\mathrm{ext}}_{i,t}
=\mathrm{clip}\Big(1-\frac{\mathbf r_{i,t}\cdot\mathbf d_{t+1}}{\rho_i},\,0,\,1\Big)\,
 \tilde{\boldsymbol\delta}{}^{\parallel}_{i,t}
+\tilde{\boldsymbol\delta}{}^{\perp}_{i,t},
\label{eq:wind_sat}
\end{equation}
where $\tilde{\boldsymbol\delta}{}^{\parallel}_{i,t}$ is the downwind component along $\mathbf d_{t+1}$ of this drive, and $\tilde{\boldsymbol\delta}{}^{\perp}_{i,t}$ is the remaining component (lift and bulge, with bounded magnitude). %
As the deviation grows, the push decreases while the restoring force increases; the two balance at some deviation, and inertia allows the clothing to swing around this equilibrium position. %

\noindent\textbf{Training only for the added influence.}
The base dynamics is first trained on wind-free data. When wind is incorporated, we freeze the base dynamics and the appearance generation network and train only the wind interface with about 5.3k parameters
(Sec.~\ref{sec:training}).
The zero-input constraint guarantees consistency before and after incorporation: when the wind strength is zero, the interface output is exactly zero and Eq.~\eqref{eq:ext} reduces to the base dynamics.
After the wind is removed, the clothing is not reset to the reference shape but continues to evolve from its current, wind-affected state, without any additional network switching or wind-removal module.

\subsection{Training and Inference}
\label{sec:training}

Appearance generation, the base dynamics, and the external-force interface are trained separately. Below, quantities with a hat $\hat{\ }$ are model outputs. %

\noindent\textbf{Appearance generation.}
The appearance generation network is initialized from LHM~\cite{qiu2025lhm} and trained on the multi-view videos of 4D-DRESS~\cite{wang20244ddress} and DNA-Rendering~\cite{cheng2023dna}, with the state $\mathbf s_t$ taken from tracked surface-point trajectories. %
It minimizes the multi-view reconstruction loss $\mathcal L_{\mathrm{mv}}$, which compares the images and silhouettes rendered from $\mathcal D(c,\mathbf s_t)$ under each view with the ground truth, together with a geometric regularizer on the Gaussian shapes (Appendix~\ref{app:appearance}). %

\noindent\textbf{Base dynamics.}
The base dynamics is trained on the wind-free trajectories of 4D-DRESS. Each sample starts from the ground-truth state $\hat{\mathbf s}_{t_0}=\mathbf s_{t_0}$ and is advanced for $K$ steps with Eq.~\eqref{eq:base}, i.e., $\hat{\mathbf s}_{t+1}=\mathcal T(\hat{\mathbf s}_t,\mathbf u_{t+1},\mathbf 0;c)$. %
The trajectory loss $\mathcal L_{\mathrm{traj}}$ compares the rollout with the ground-truth positions, velocities, and edges between neighboring points (Appendix~\ref{app:training}). %
All networks of the base dynamics minimize the weighted sum %
\begin{equation}
\mathcal L_{\mathrm{dyn}}
=\mathcal L_{\mathrm{traj}}
+\lambda_\alpha\,\mathcal L_{\mathrm{att}}
+\lambda_{\mathrm s}\,\mathcal L_{\mathrm{stop}}
+\lambda_{\mathrm r}\,\mathcal L_{\mathrm{ret}}. %
\label{eq:obj_dyn}
\end{equation}
The second term is the attachment supervision, a binary cross-entropy $\mathrm{BCE}(p_{i,t},y_{i,t})$: $y_{i,t}\in[0,1]$ indicates, as judged from the ground-truth trajectories, whether the point moves rigidly with the body, and $p_{i,t}$ is the attachment probability given by the attachment network. %
The last two terms act on free rollouts that do not see the ground truth: when the body is frozen (stop), the per-step displacement of the clothing should fall below a tolerance; after the loose points of a static sample are randomly pushed away (ret), the rollout should return to the ground-truth rest shape. %
Training takes place only in the state space, without rendering.

\noindent\textbf{External-force interface.}
We use monocular videos with per-frame annotations of wind direction and strength, and supervise with trajectories obtained by monocular tracking and lifted to 3D. During training, only the interface parameters $\phi$ are optimized, and neither the base dynamics (including $\beta$) nor the appearance generation network is updated: starting from the ground-truth state, the state is advanced with Eq.~\eqref{eq:ext} as $\hat{\mathbf s}_{t+1}=\mathcal T(\hat{\mathbf s}_t,\mathbf u_{t+1},\mathbf w_{t+1};c)$, and we solve %
\begin{equation}
\min\nolimits_{\phi}\,\mathcal L^{\Omega}_{\mathrm{traj}}+\lambda_{\mathrm s}\,\mathcal L_{\mathrm{stop}}+\lambda_{\mathrm r}\,\mathcal L_{\mathrm{ret}},\quad
\Omega=\{t:\,q_t>0\},
\label{eq:obj_ext}
\end{equation}
i.e., $\mathcal L_{\mathrm{traj}}$ is computed only on the points visible in the video and the windy target frames $\Omega$, and the two free-rollout terms of Eq.~\eqref{eq:obj_dyn} are kept (Appendix~\ref{app:training}). %
Frames after the wind stops do not enter the trajectory loss, so the evolution after the wind is removed is not fitted by the interface but is generated entirely by the frozen base dynamics. %

\noindent\textbf{Inference.}
For a new subject, we first obtain the individual condition $c$ and the reference shape feed-forward from a single photo and initialize $\mathbf s_0$ with the reference shape moving with the body ($\mathbf x_{i,0}=\boldsymbol\ell_{i,0}$, at rest relative to the body). %
Then, according to the body motion and the external input, the state is advanced step by step with Eq.~\eqref{eq:ext}; at each step, $\mathcal D(c,\mathbf s_t)$ generates 3D Gaussians, and images are rendered under the target pose and viewpoint. %

\setcounter{dbltopnumber}{1}%
\begin{figure*}[t]
\centering
\begin{minipage}{.96\textwidth}{\small
\hspace*{0.00106\linewidth}\makebox[0.12766\linewidth]{Reference}\makebox[0.21755\linewidth]{GT}%
\makebox[0.21755\linewidth]{LHM++}\makebox[0.21755\linewidth]{DynaAvatar}\makebox[0.21755\linewidth]{NeuAvatar}\hfill}\end{minipage}\\[2pt]%
\includegraphics[width=.96\textwidth]{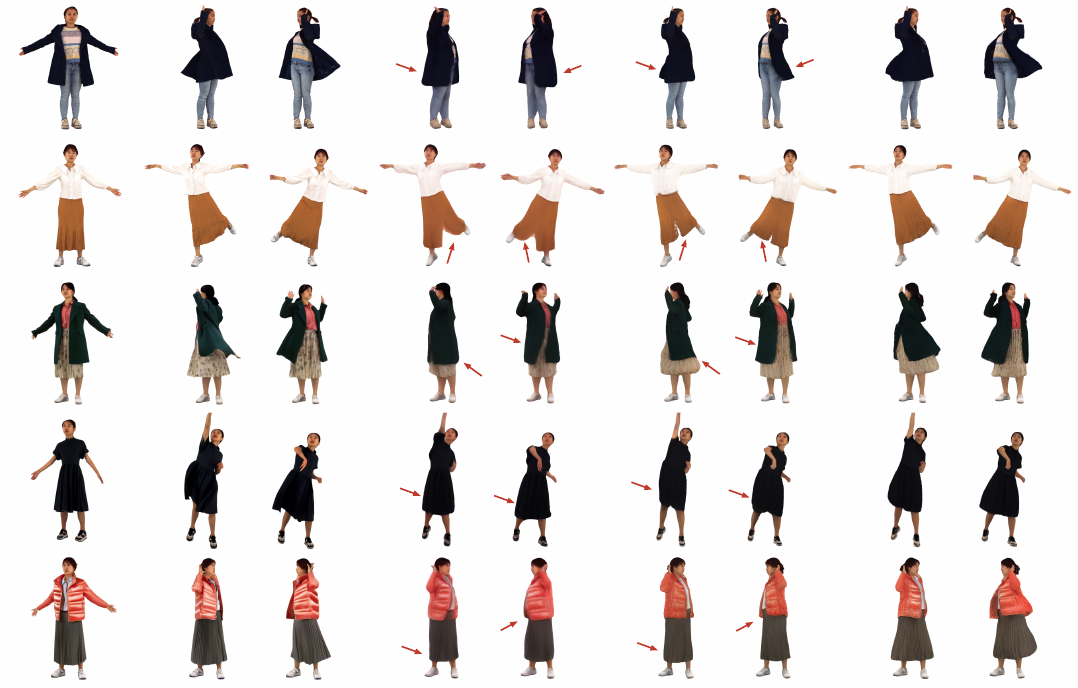}
\caption{Comparison with LHM++ and DynaAvatar on motion sequences without wind. Red arrows mark regions where the baselines deviate from the GT column in garment shape.}
\label{fig:restyle}
\end{figure*}

\begin{figure*}[t]
\centering
\includegraphics[width=.96\textwidth]{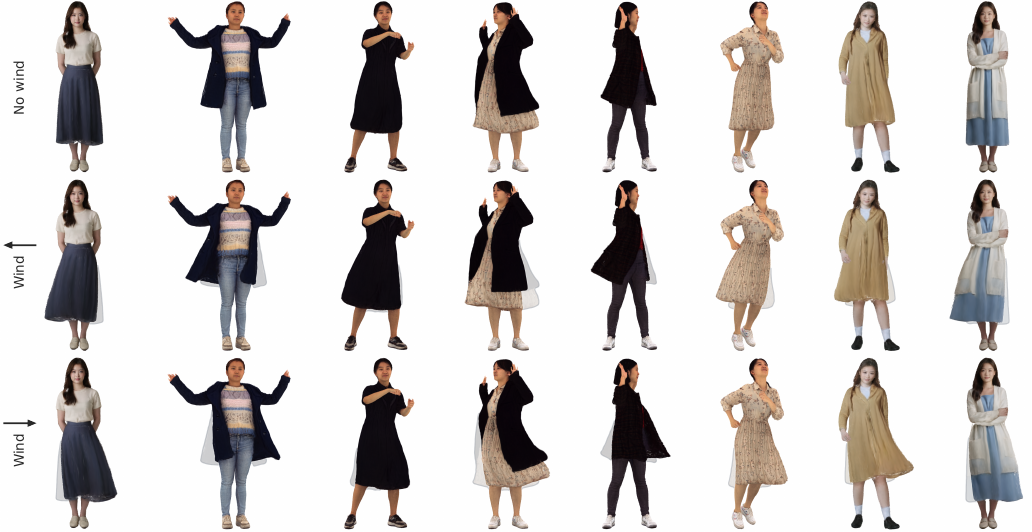}
\vspace{-2pt}
\caption{The same avatars at the same instant without wind and with wind from either side (arrows: wind direction); a faint gray silhouette with a hairline marks the garment outline without wind. Columns 1, 2 and 8 are at rest; in columns 3 to 6 the wind blows while the body moves, and in column 7 it starts after the body stops. Columns 1 and 8 are held-out clips of our wind videos and column 7 is a stock video.}
\label{fig:wind}
\vspace{-1pt}
\end{figure*}

\section{Experiments}
\label{sec:experiments}

\subsection{Experimental Setup}
\label{sec:exp_setup}

\noindent\textbf{Datasets.}
We train on 643 multi-view sequences: 415 from 4D-DRESS~\cite{wang20244ddress} for the appearance generator and the base transition, and 228 from DNA-Rendering~\cite{cheng2023dna} for the appearance generator.
We test on 83 4D-DRESS sequences that are in neither our training list nor DynaAvatar's public one, 18 of them with skirts, and, for qualitative comparison, on generated videos.
The response to wind is trained on 77 generated wind clips and tested on held-out clips and an in-the-wild video.

\noindent\textbf{Baselines.}
We compare with the single-image feed-forward methods LHM~\cite{qiu2025lhm} and LHM++~\cite{qiu2025lhmpp}, which animate the reconstruction by skinning, and DynaAvatar~\cite{kwon2026dynaavatar}, which regresses clothing deformation conditioned on body motion.
All methods use their official weights and the same SMPL-X~\cite{pavlakos2019smplx} sequence with ground-truth (GT) body shape.

\noindent\textbf{Metrics.}
The garment motion error is the relative error of the frame-to-frame change of the garment silhouette with respect to the capture's, following the dtSSD measure of video matting~\cite{erofeev2015perceptually} (supplementary material).
We also report Boundary IoU (B-IoU)~\cite{cheng2021boundary}, LPIPS~\cite{zhang2018unreasonable} and PSNR; IoU, SSIM~\cite{wang2004ssim} and DISTS~\cite{ding2022dists} are in the supplementary material.

\noindent\textbf{Implementation details.}
The state is advanced and rendered in steps of 1/15\,s.
On a single A800 GPU, a state transition takes 15\,ms and a frame is generated in 0.87\,s, compared with 4.4\,s for DynaAvatar.
More details are in the supplementary material.

\subsection{Comparison with State-of-the-Art}
\label{sec:exp_cmp}

\begin{table}[t]
\centering
\captionsetup{position=above}
\caption{Comparison on 83 held-out 4D-DRESS sequences without wind (right: the 18 with skirts). Motion: garment motion error (Sec.~\ref{sec:exp_setup}).}
\fontsize{7.3}{8.8}\selectfont
{\setlength{\tabcolsep}{0.9pt}\begin{tabular*}{\columnwidth}{@{\extracolsep{\fill}}lcccccccc@{}}
\toprule
 & \multicolumn{4}{c}{All (83)} & \multicolumn{4}{c}{Skirt (18)} \\
\cmidrule(lr){2-5}\cmidrule(l){6-9}
Method & Motion$\downarrow$ & B-IoU$\uparrow$ & LPIPS$\downarrow$ & PSNR$\uparrow$ & Motion$\downarrow$ & B-IoU$\uparrow$ & LPIPS$\downarrow$ & PSNR$\uparrow$ \\
\midrule
LHM & 1.206 & 0.649 & 0.0650 & 20.39 & 0.907 & 0.649 & 0.0674 & 20.46 \\
LHM++ & 1.004 & 0.716 & 0.0548 & 21.72 & 0.814 & 0.714 & 0.0573 & 21.92 \\
DynaAvatar & 0.671 & 0.819 & 0.0420 & 24.45 & 0.661 & 0.765 & 0.0493 & 24.16 \\
Ours & \textbf{0.633} & \textbf{0.830} & \textbf{0.0388} & \textbf{24.51} & \textbf{0.572} & \textbf{0.812} & \textbf{0.0439} & \textbf{24.42} \\
\bottomrule
\end{tabular*}}
\label{tab:cmp}
\end{table}

\noindent\textbf{Quantitative results.}
On both test sets (Table~\ref{tab:cmp}), NeuAvatar achieves the best results in every column, with larger differences to DynaAvatar on the skirt sequences. %
Its garment silhouette changes from frame to frame most like the capture and its contours are the most accurate, at no cost in image quality: it follows the captured clothing motion more closely than the baselines. %

\noindent\textbf{Qualitative results.}
In Fig.~\ref{fig:restyle}, NeuAvatar produces more natural clothing dynamics than LHM++ and DynaAvatar, whose results show artifacts such as split or inflated skirts.

When the body stops abruptly, NeuAvatar's loose clothing continues to move and then settles, whereas DynaAvatar's keeps its shape and LHM++'s output does not change (supplementary material), consistent with clothing that carries its own state.

\subsection{Results under Wind}
\label{sec:exp_wind}

\noindent\textbf{Response to wind.}
Figure~\ref{fig:wind} keeps the body motion fixed and changes only the wind input; the baselines have no wind input.
Skirts, dresses and coats are blown downwind in all eight columns, at rest, while the body moves and after a stop; the body keeps the same pose with and without wind, and no garment moves against the wind.
The wind thus drives the clothing independently of the body motion.

\noindent\textbf{Adding wind to frozen dynamics.}
Following the protocol of Sec.~\ref{sec:training}, only the external-force interface (5,349 parameters) is trained on the wind clips, with the base dynamics and the appearance generation frozen.
Without wind, the rollout is bitwise identical to that of the frozen dynamics.
With wind, the loose regions move downwind, further under stronger wind, while the tightly fitting ones stay in place on a body at rest (Table~\ref{tab:abl}c); after the wind stops, the state is not reset and the frozen dynamics returns the clothing toward rest.
For wind, learning only how it drives the state thus suffices.
Sec.~\ref{sec:exp_abl} compares with a tuned spring--damper base.

\begin{table}[!t]
\centering
\captionsetup{position=above}
\caption{Controlled studies of (a) the state input, (b) wind-driven rollouts with alternative base transitions (reference-track error), (c) the wind-interface components and (d) the transition components. In (c), displacements are in mm against the same rollout without wind; Last 2\,s: change from 13 to 15\,s.}
\footnotesize
{\setlength{\tabcolsep}{3pt}\begin{tabular*}{\columnwidth}{@{\extracolsep{\fill}}lcccc@{}}
\toprule
(a) State input, All (83) & Motion$\downarrow$ & B-IoU$\uparrow$ & LPIPS$\downarrow$ & PSNR$\uparrow$ \\
\midrule
w/o state input & 0.684 & 0.814 & 0.0419 & 23.90 \\
Full & \textbf{0.633} & \textbf{0.830} & \textbf{0.0388} & \textbf{24.51} \\
\bottomrule
\end{tabular*}}\\[5pt]
{\setlength{\tabcolsep}{3pt}\begin{tabular*}{\columnwidth}{@{\extracolsep{\fill}}lccc@{}}
\toprule
(b) Wind-driven rollout, held-out (cm)$\downarrow$ & Pre-wind & Wind on & Wind off \\
\midrule
Tuned spring--damper & 1.15 & 6.28 & 6.67 \\
Full & \textbf{0.61} & \textbf{3.69} & \textbf{3.42} \\
\bottomrule
\end{tabular*}}\\[5pt]
{\setlength{\tabcolsep}{3pt}\begin{tabular*}{\columnwidth}{@{\extracolsep{\fill}}lccc@{}}
\toprule
(c) Wind interface, body at rest & Tight, 4\,s$\downarrow$ & Loose, 4\,s $\to$ 15\,s & Last 2\,s \\
\midrule
w/o interface & 0 & 0 $\to$ 0 & 0 \\
w/o looseness modulation & 30.2 & 37.4 $\to$ 37.6 & 0.0 \\
w/o deviation limit $\rho$ & 0.4 & 79.9 $\to$ 129.1 & 8.9 \\
Full & 0.4 & 70.8 $\to$ 74.2 & 0.1 \\
\bottomrule
\end{tabular*}}\\[5pt]
{\setlength{\tabcolsep}{3pt}\begin{tabular*}{\columnwidth}{@{\extracolsep{\fill}}lcc@{}}
\toprule
(d) Transition components, Skirt (18) & Offset, 4\,s (mm)$\downarrow$ & Settling (s) \\
\midrule
w/o restoring term $\boldsymbol\delta^{\mathrm{rest}}$ & 50 & 1.8 \\
w/o internal force $\boldsymbol\delta^{\mathrm{int}}$ & $<$1 & 3.2 \\
Full & $<$1 & 1.7 \\
\bottomrule
\end{tabular*}}
\label{tab:abl}\label{tab:abl_wind}
\end{table}
\subsection{Ablations and Controlled Comparisons}
\label{sec:exp_abl}

\noindent\textbf{State input.} We remove the state input from the generator and evaluate on the held-out sequences (Table~\ref{tab:abl}a). All metrics degrade, confirming that the generated appearance depends on the state.

\noindent\textbf{Wind-driven rollout comparison.} In Table~\ref{tab:abl}b, we replace the learned base transition with a tuned spring--damper (a damped spring toward the reference shape, two coefficients shared by all points), keeping the state, its initialization and the generator. Each base is fitted without wind, frozen and given its own wind interface, trained identically. On held-out wind clips, both are rolled out without state resets; we report the reference-track error before (bases only), during and after the wind, with reference tracks lifted from the videos by point tracking and monocular depth. This isolates the gain of the learned transition.

\noindent\textbf{Looseness modulation and deviation limit.} We apply a constant wind to a body at rest (Table~\ref{tab:abl_wind}c). %
 Without the looseness modulation, the tightly fitting regions move as well, and the loose ones move less. Without the deviation limit $\rho$, the push does not decrease as the clothing is displaced, and the loose regions are still moving after 15\,s of wind instead of settling. Together, the two terms confine the wind to the loose regions and let them settle.

\noindent\textbf{Restoring term and internal force.} We stop the body abruptly, hold it still and follow the loose points (Table~\ref{tab:abl}d). Without the restoring term, the clothing stays displaced from its reference shape; without the internal force, it takes longer to settle. Restoration and coupling thus bring the clothing back and speed its settling.

\section{Conclusion}
\label{sec:conclusion}

We presented NeuAvatar, which recasts feed-forward dynamic avatars from motion-conditioned deformation regression into neural dynamical simulation.
An avatar created from a single image maintains a subject-agnostic clothing state; a structured transition model shared across subjects advances this state recursively, and a state-conditioned generator renders it, without per-subject optimization.
New drives are added through a small interface: for wind, training an external-force interface with 5.3k parameters on top of the frozen dynamics suffices to produce the response.
On held-out 4D-DRESS sequences, NeuAvatar achieves the best results on all metrics. Its clothing keeps evolving after the body stops and responds to wind.
We hope this paradigm helps move single-image avatars from reconstructing how a person looks toward simulating how their clothing evolves in the world.

\newpage
\section*{LLM Usage Statement}
Under the authors' direction, we used Claude (Anthropic), a large language model, through an agentic coding assistant to assist with code development, figure design, experimental analysis, and writing.
\emph{Code and experiments:} The model assisted in writing and modifying implementation code, experiment and evaluation scripts, and scripts for rendering figures and the supplementary video. It also launched and monitored experiments and compiled result tables. All related decisions were made by the authors.
\emph{Figures and data:} The base layer of Fig.~\ref{fig:overview} was redrawn by Nano Banana Pro (Google) from a layout provided by the authors. The wind videos used for training and for columns 1 and 8 of Fig.~\ref{fig:wind} were generated with Kling (Kuaishou). The LLM assisted in reading garment attributes from rendered views of the outfits to derive looseness labels.
\emph{Writing:} The model assisted in drafting and revising parts of the text, including the related work, based on the authors' outlines and notes, translated the authors' drafts of the introduction, the method and the appendix into English, and polished the wording.
The research problem, core idea, and method design are the authors'. The authors reviewed the code and text, verified the reported numbers against the experiment records and each citation against its source, and take full responsibility for the content of this paper.

{
    \small
    \bibliographystyle{ieeenat_fullname}
    \bibliography{references}
}

\clearpage
\setcounter{dbltopnumber}{2}%
\raggedbottom
\clubpenalty=10000 \widowpenalty=10000 \makeatletter\@clubpenalty=\clubpenalty\makeatother
\maketitlesupplementary
\setcounter{section}{0}
\renewcommand{\thesection}{S\arabic{section}}
\renewcommand{\theHsection}{supp.\arabic{section}}
\setcounter{figure}{0}
\setcounter{table}{0}
\setcounter{equation}{0}
\renewcommand{\thetable}{S\arabic{table}}
\renewcommand{\thefigure}{S\arabic{figure}}
\renewcommand{\theequation}{S\arabic{equation}}
\renewcommand{\theHtable}{S.\arabic{table}}
\renewcommand{\theHfigure}{S.\arabic{figure}}
\renewcommand{\theHequation}{S.\arabic{equation}}

\noindent This part provides the material that the main text defers to the supplementary material, together with further results (Secs.~\ref{sec:s_stop}--\ref{sec:s_cmp}), and method and evaluation details (Appendices~\ref{app:condition}--\ref{app:eval}; Appendices~\ref{app:condition}--\ref{app:training} are those cited in Sec.~3 of the main text).

\section{After the Body Stops}
\label{sec:s_stop}
\begin{figure}[!htb]
\centering
\includegraphics[width=0.92\linewidth]{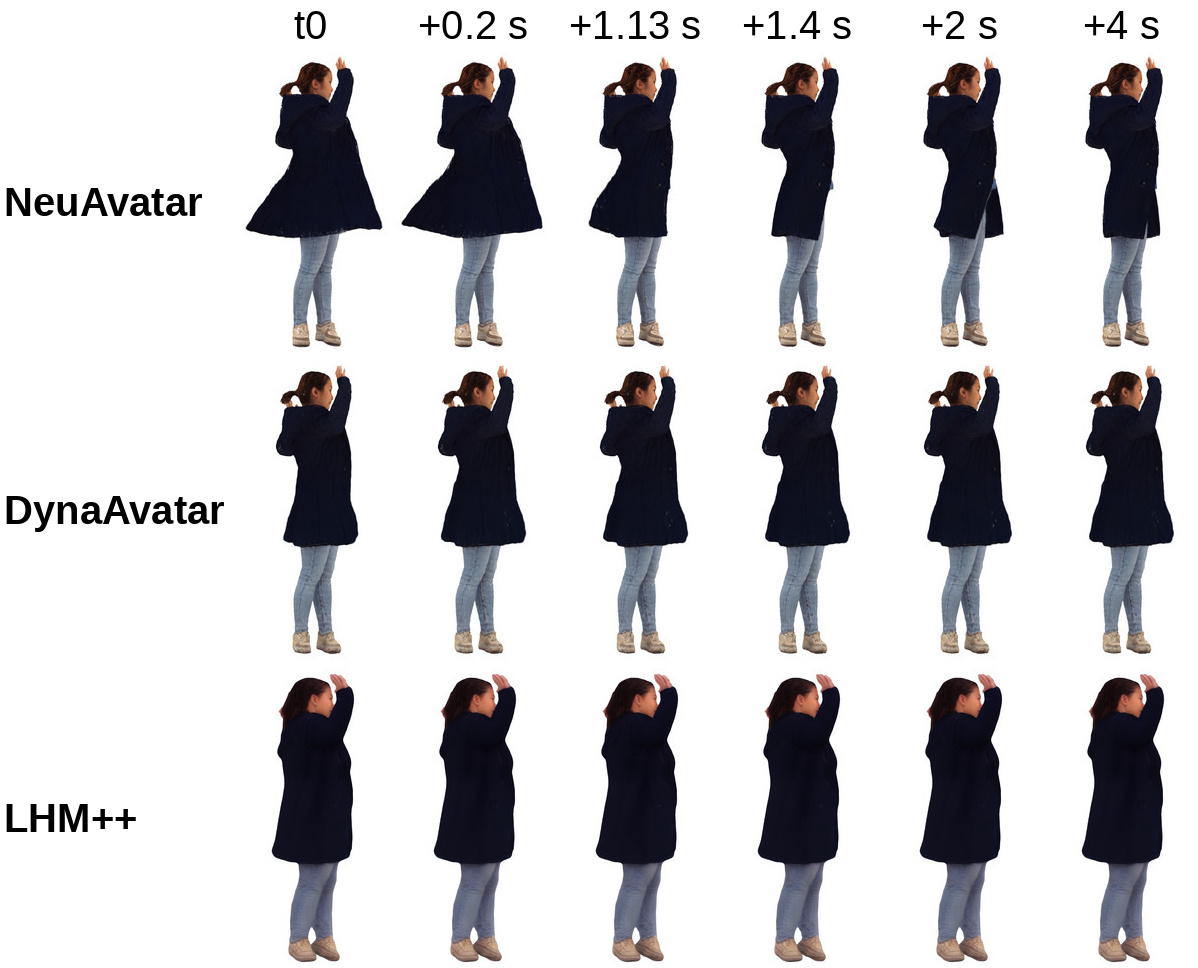}
\caption{The body stops at $t_0$ and is then held, shown on the coat of Fig.~1.}
\label{fig:s_stop}
\end{figure}

\begin{figure}[!b]
\centering
\includegraphics[width=\linewidth]{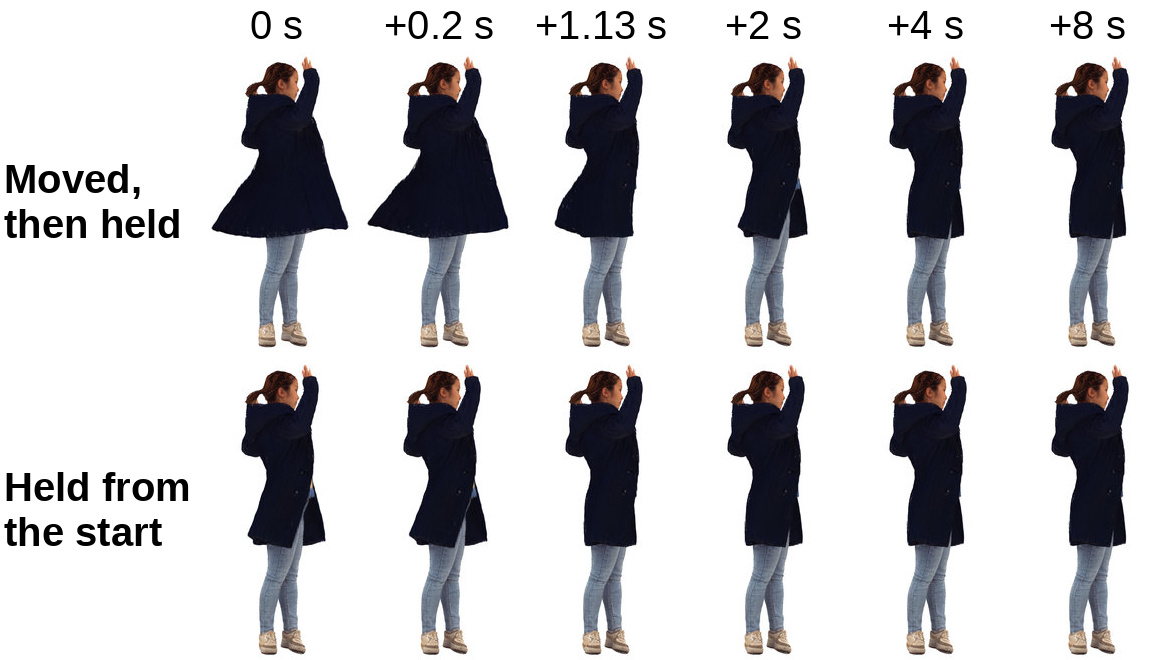}
\caption{Same pose, different state. Both rows show the same body pose in every column; only the history before the first column differs: the motion of Fig.~\ref{fig:s_stop} (top) or the pose held from the start (bottom).}
\label{fig:s_samepose}
\end{figure}

Motion-conditioned avatars predict the clothing of each frame from the body pose and its recent history.
NeuAvatar instead maintains the state of the clothing and advances it recursively (Eq.~(1) of the main paper); the transition reads no motion-history sequence.
The clothing at a given body pose therefore depends on the state from which the pose is reached (Figs.~\ref{fig:s_stop} and~\ref{fig:s_samepose}).

Fig.~\ref{fig:s_stop} shows the stop comparison of Sec.~4.2 of the main paper: after the stop, NeuAvatar's coat keeps moving and then settles, whereas DynaAvatar's takes a fixed shape almost at once and LHM++'s output does not change.

\risk{We also test the case where the body motion stops abruptly and the pose is then held. As Table~\ref{tab:s_stop} shows, NeuAvatar's loose clothing keeps moving after the stop and then comes to rest, whereas DynaAvatar's reaches its final shape much sooner and the outputs of LHM and LHM++ do not change, consistent with clothing that carries its own~state.}

\begin{table}[!htb]
\centering
\captionsetup{position=above}
\caption{\risk{The body stops abruptly and then holds its pose (no wind). Time to rest: time after the stop from which the silhouette stays at its final shape, within a tolerance common to all methods. Largest change: largest area by which the silhouette differs from its shape at the stop, in \% of its area at the stop. Median (range) over the examples.}}
\label{tab:s_stop}
\footnotesize
{\color{riskblue}\setlength{\tabcolsep}{3pt}\begin{tabular*}{\columnwidth}{@{\extracolsep{\fill}}lcc@{}}
\toprule
 & Time to rest (s) & Largest change (\%) \\
\midrule
LHM & 0 & 0 \\
LHM++ & 0 & 0 \\
DynaAvatar & 0.17 (0.07--0.53) & 1.8 (0.9--4.0) \\
Ours & 3.10 (3.00--3.47) & 13.8 (9.5--22.5) \\
\bottomrule
\end{tabular*}}
\end{table}

\noindent\textbf{Same pose, different state.}
In Fig.~\ref{fig:s_samepose}, after a motion the coat is still flared and then falls closed, ending in the shape of the rollout whose pose is held from the start.

\section{Results under Wind}
\label{sec:s_wind}

\begin{figure*}[t]
\centering
\includegraphics[width=0.77\textwidth]{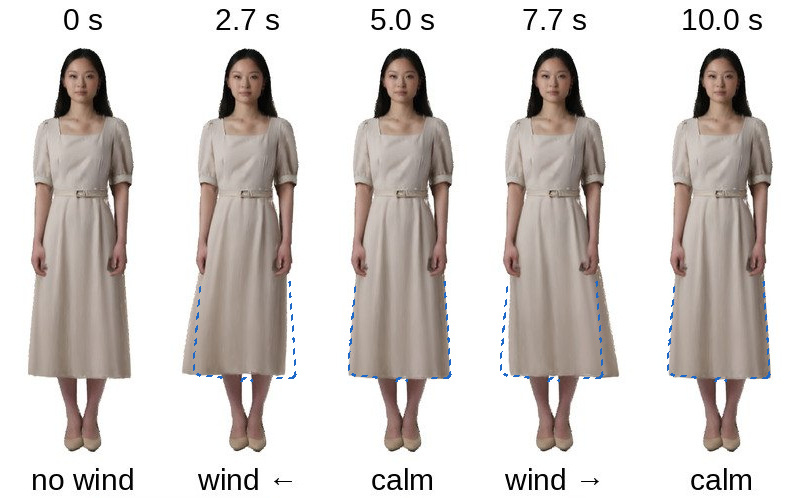}
\caption{A wind cycle on a standing avatar: the dress is pushed downwind, returns toward rest when the wind stops, and is pushed the other way by the opposite wind. The blue dashed outline, drawn on top of each frame, marks the skirt at 0\,s, before the wind.}
\label{fig:s_windcycle}
\end{figure*}

\noindent\textbf{Response to wind.}
Fig.~\ref{fig:s_windcycle} follows a wind cycle on a standing avatar.

\noindent\textbf{Wind strength.}
With the interface trained on frozen dynamics (Sec.~4.3 of the main paper), the loose regions move further downwind under stronger wind (Table~\ref{tab:s_frozen}).

\begin{table}[!htb]
\centering
\captionsetup{position=above}
\caption{Interface trained on frozen dynamics: downwind displacement of the loose regions on a body at rest after 4\,s of wind, relative to strength 1.}
\label{tab:s_frozen}
\footnotesize
{\setlength{\tabcolsep}{3pt}\begin{tabular*}{\columnwidth}{@{\extracolsep{\fill}}lcccc@{}}
\toprule
Wind strength & 0.5 & 1 & 1.5 & 2 \\
\midrule
Relative displacement & 0.59 & 1 & 1.29 & 1.55 \\
\bottomrule
\end{tabular*}}
\end{table}

\begin{figure*}[t]
\centering
\includegraphics[width=0.93\textwidth]{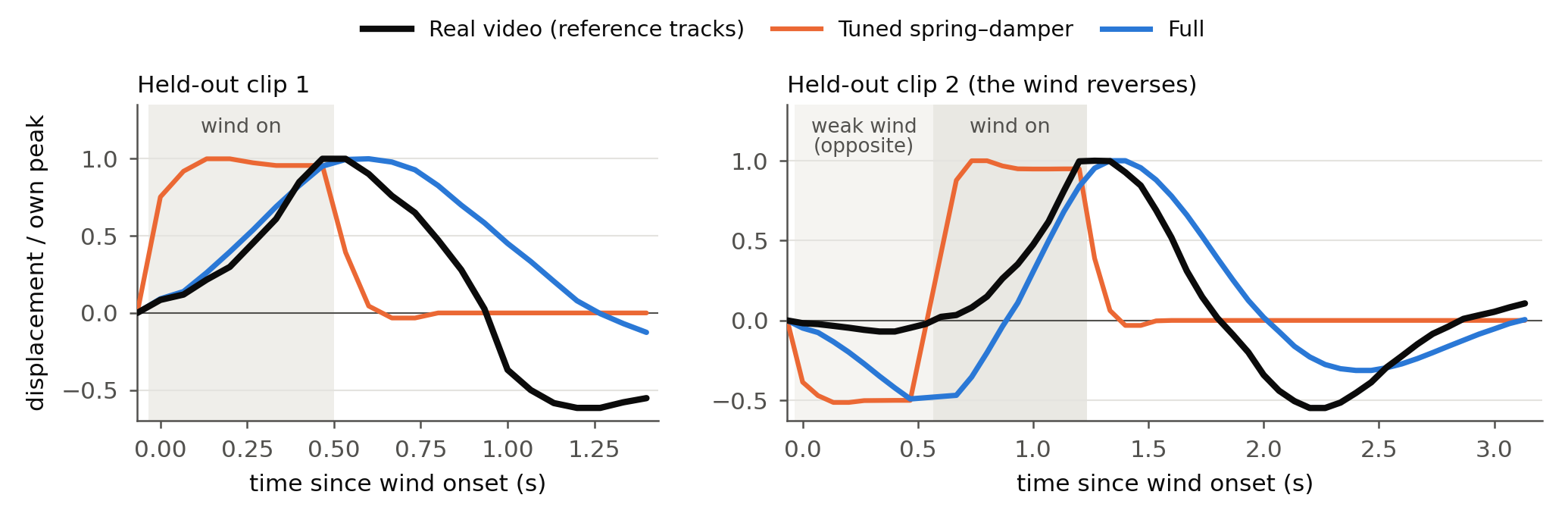}
\caption{Response to the wind on two held-out wind clips: downwind displacement of the loose regions over time, each curve divided by its own peak. Shaded: the wind blows.}
\label{fig:s_resp}
\end{figure*}

\noindent\textbf{Spring--damper base.}
Following Sec.~4.4 of the main paper, each base is fitted without wind, frozen and given its own wind interface.
On held-out wind clips, the tuned spring--damper follows each change of the wind within one or two steps and is back at rest within three steps after the wind stops, whereas the learned transition builds up and releases gradually and, in the clips of Fig.~\ref{fig:s_resp}, swings back past rest as the real clothing does (Table~\ref{tab:s_t2b}, Fig.~\ref{fig:s_resp}).

\begin{table}[!htb]
\centering
\captionsetup{position=above}
\caption{Wind-driven rollouts on held-out wind clips with the two bases of Table~2(b) of the main paper: time for the downwind displacement of the loose regions to reach 80\,\% of its maximum after the wind sets in (Rise) and to fall to half after it stops (Decay), and correlation over time with the response in the real video (Corr.); medians over clips.}
\label{tab:s_t2b}
\footnotesize
{\setlength{\tabcolsep}{3pt}\begin{tabular*}{\columnwidth}{@{\extracolsep{\fill}}lccc@{}}
\toprule
 & Rise (s) & Decay (s) & Corr.$\uparrow$ \\
\midrule
Real video & 0.75 & 0.41 & -- \\
Tuned spring--damper & $<$0.07 & 0.06 & 0.36 \\
Full & 0.54 & 0.52 & 0.82 \\
\bottomrule
\end{tabular*}}
\end{table}

\section{Further Comparisons}
\label{sec:s_cmp}

\noindent\textbf{Garment motion error.}
The garment motion error of Table~1 compares how the garment silhouette changes from one frame to the next with the same change in the capture, adapted from the dtSSD measure of video matting~\cite{erofeev2015perceptually}.
Let $\hat M_t$ and $M_t$ be the binary garment masks of a method and of the capture at frame $t$, i.e., the silhouettes with the captured skin region excluded.
With the changes $\Delta\hat M_t=\hat M_t-\hat M_{t-1}$ and $\Delta M_t=M_t-M_{t-1}$ between consecutive frames,
\begin{equation}
E_{\mathrm{motion}}=\frac{\sum_t\|\Delta\hat M_t-\Delta M_t\|_1}{\sum_t\|\Delta M_t\|_1},
\label{eq:s_motion}
\end{equation}
where $\|\cdot\|_1$ sums over pixels and $t$ runs over the frames of a sequence; $E_{\mathrm{motion}}$ is then averaged over sequences.

\noindent\textbf{Remaining metrics.}
Table~\ref{tab:supp_imgmetrics} reports IoU, SSIM and DISTS for the comparison of Table~1.

\begin{table}[!htb]
\centering
\captionsetup{position=above}
\caption{IoU, SSIM and DISTS on the held-out sequences of Table~1.}
\label{tab:supp_imgmetrics}
\footnotesize
{\setlength{\tabcolsep}{3pt}\begin{tabular*}{\columnwidth}{@{\extracolsep{\fill}}lcccccc@{}}
\toprule
 & \multicolumn{3}{c}{All (83)} & \multicolumn{3}{c}{Skirt (18)} \\
\cmidrule(lr){2-4}\cmidrule(l){5-7}
Method & IoU$\uparrow$ & SSIM$\uparrow$ & DISTS$\downarrow$ & IoU$\uparrow$ & SSIM$\uparrow$ & DISTS$\downarrow$ \\
\midrule
LHM & 0.817 & 0.925 & 0.1530 & 0.827 & 0.921 & 0.1551 \\
LHM++ & 0.868 & 0.933 & 0.1402 & 0.869 & 0.929 & 0.1407 \\
DynaAvatar & 0.917 & 0.948 & 0.1155 & 0.903 & 0.940 & 0.1271 \\
Ours & \textbf{0.920} & \textbf{0.949} & \textbf{0.1025} & \textbf{0.917} & \textbf{0.941} & \textbf{0.1127} \\
\bottomrule
\end{tabular*}}
\end{table}

\appendix
\makeatletter
\def\@seccntformat#1{\ifstrequal{#1}{section}{Appendix~}{}\csname the#1\endcsname\quad}
\makeatother
\section{Individual Condition, State Points, and Coordinates}
\label{app:condition}

\noindent\textbf{Individual condition and state points.}
The photo is processed once: it gives the individual condition $c$ and the reference shape to which the state points are bound, and neither changes during a rollout.
The single-image reconstruction network of LHM~\cite{qiu2025lhm} maps the photo to per-point latents on the SMPL-X template, which form the individual condition $c$.
The $N$ state points are sampled from the Gaussians decoded from $c$; their positions $\mathbf x_{i,\mathrm{ref}}$ form the reference shape.
Each point inherits the template coordinates $\bar{\mathbf x}_i$ and the skinning of its Gaussian, which gives its skinned position $\boldsymbol\ell_{i,t}$.
A per-point feature $\mathbf e_i$, computed once from $\bar{\mathbf x}_i$ and $c$, carries the individual information to the transition networks.

\noindent\textbf{Coordinates.}
Positions are body-local, $\mathbf x^{\mathrm{local}}=R_t^\top(\mathbf x-\boldsymbol\tau_t)$, with $R_t$ and $\boldsymbol\tau_t$ the SMPL-X root rotation and translation of step $t$.
Body-local coordinates make the state independent of the absolute position and heading of the body, so that one transition applies to every sequence.
Velocities, accelerations and skinning displacements are finite differences taken after mapping the earlier positions into the current body frame, so the root motion is removed from the positions but retained in these differences; the root motion additionally conditions the body-driving term (Appendix~\ref{app:dynamics}).

\noindent\textbf{Looseness predictor.}
The looseness $\beta_i=\sigma(\mathrm{MLP}_\beta(\mathbf e_i))$ is predicted from the per-point feature; the predictor is trained offline on looseness labels of the training garments and then kept fixed.
The looseness is a static attribute of each point that tells the dynamics which parts of the clothing hang free; the attachment degree (Appendix~\ref{app:dynamics}) and the wind interface (Appendix~\ref{app:wind}) both read it.

\section{Base Dynamics}
\label{app:dynamics}
This appendix gives the form of each term of Eq.~(3) of the main paper and the constraints built into it.
Each term has its own role: the transport part of Eq.~(3) carries inertia and body following, and the three corrections add the excitation by the body, the pull toward a rest shape, and the coupling between neighboring points.

\noindent\textbf{Attachment degree.}
A shared attachment network gives an attachment probability
$p_{i,t}=\sigma\big(f_s(\mathbf e_i)+f_d(\boldsymbol\kappa_{i,t})\big)$,
with a static part $f_s$ on the per-point feature and a dynamic part $f_d$ on the current motion variables $\boldsymbol\kappa_{i,t}$ of the point (velocity, acceleration, skinning displacement and residual); $p_{i,t}$ is the quantity supervised by $\mathcal L_{\mathrm{att}}$ in Eq.~(6).
The attachment degree $\alpha_{i,t}$ increases with $p_{i,t}$ and is blended toward 1 as the looseness ramp $\psi_i\in[0,1]$ (0 for tight, 1 for loose points) decreases, so that tight points follow the skinning displacement.

\noindent\textbf{Body-driving term.}
$\boldsymbol\delta^{\mathrm{body}}_{i,t}=m_t\,\mathbf b_{i,t}$, where $\mathbf b_{i,t}$ is predicted by a network that attends among the state points and to the individual condition, is conditioned on the body motion of the step, and does not read the velocity of the clothing.
The gate $m_t\in[0,1]$ is exactly 0 for a body at rest, so this term vanishes after a stop.

\noindent\textbf{Restoring term.}
The restoring term is the negative gradient of a non-negative potential of the residual,
\begin{equation}
\begin{aligned}
\Phi_i(\mathbf r)&=\mathrm{softplus}\big(\mathrm{MLP}_\Phi([\mathbf h_i,\mathbf r])\big)+\Phi_{\mathrm{q}}(\mathbf r),\\
\boldsymbol\delta^{\mathrm{rest}}_{i,t}&=-\,\partial\Phi_i/\partial\mathbf r\,\big|_{\mathbf r_{i,t}},
\end{aligned}
\label{eq:supp_rest}
\end{equation}
\looseness=-1 where $\Phi_{\mathrm q}$ is the quadratic term centered at the reference shape and $\mathbf h_{i}$ encodes $\mathbf e_i$, the pose and the direction of gravity.
As the negative gradient of a potential, the term always points toward lower potential; the learned part lets the rest shape differ from the reference shape with the individual, the pose and the direction of gravity.

\noindent\textbf{Internal force.}
The internal force acts on the loose points and combines an elastic pull of the residual toward its mean over the neighboring points in template space, $-k_{\mathrm{el}}\,\psi_i\,(\mathbf r_i-\langle\mathbf r\rangle_i)$, and a viscous damping of the motion relative to the neighbors, $-k_{\mathrm v}\,\psi_i\,(\dot{\mathbf r}_i-\langle\dot{\mathbf r}\rangle_i)$, with $k_{\mathrm{el}},k_{\mathrm v}>0$ and $\dot{\mathbf r}$ the change of the residual over the last step; a patch that moves as a whole is not damped.

\section{External-Force Interface for Wind}
\label{app:wind}
The interface adds one displacement correction per point and step, of the same kind as the corrections of Eq.~(3) of the main paper.
For each point, the interface reads the wind direction and strength, the looseness and the template coordinates of the point, and predicts a push magnitude $\mu_{i,t}\ge0$, a lift-and-bulge vector $\mathbf g_{i,t}$ of bounded magnitude, and the deviation limit $\rho_i>0$.
The correction of Eqs.~(4)--(5) of the main paper is
\begin{align}
\boldsymbol\delta^{\mathrm{ext}}_{i,t}=q_{t+1}\,\beta_i\,\Big[&\mu_{i,t}\,
\mathrm{clip}\Big(1-\frac{\mathbf r_{i,t}\cdot\mathbf d_{t+1}}{\rho_i},0,1\Big)\,\mathbf d_{t+1}\notag\\
&+\mathbf g_{i,t}\Big],
\label{eq:supp_wind}
\end{align}
where the first term is the clipped downwind push of Eq.~(5) and the second its remaining lift and bulge.
The downwind push is never directed against the wind and vanishes once the downwind deviation reaches $\rho_i$, so the push and the restoring term balance at a finite deviation instead of the clothing being pushed further and further.
The factor $\beta_i$ scales the correction with the looseness, and for $q_{t+1}=0$ the correction is exactly zero, so the rollout without wind is that of the base dynamics.

\section{Appearance Generation Network}
\label{app:appearance}

The Gaussians are regenerated in canonical space at every step from the individual condition and the current state; the target pose is used only afterwards, for skinning.
The state enters as an unordered set of points; each Gaussian query attends to the state points relevant to it, without a fixed assignment.

\noindent\textbf{Losses.}
The reconstruction loss $\mathcal L_{\mathrm{mv}}$ compares, in every training view, the rendered image with the captured one by an L1 and an LPIPS~\cite{zhang2018unreasonable} term, and the rendered silhouette with the captured mask by an L1 term.
The geometric regularizer on the Gaussian shapes is a graph-Laplacian smoothness term on the scales and the rotations of Gaussians that are neighbors on the template.

\section{Training Objectives}
\label{app:training}

\noindent\textbf{Trajectory loss.}
The base dynamics is trained on its own rollouts: a sample starts from a ground-truth state and is advanced for $K$ steps, so that the transition is also trained on states that it predicted itself.
With $\hat{\mathbf r}_{i,t}$ and $\mathbf r_{i,t}$ the predicted and ground-truth residuals, $\Delta$ the change over one step, $\mathcal E$ the edges between neighboring points in template space and $\mathbf r_{ij,t}=\mathbf r_{i,t}-\mathbf r_{j,t}$,
\begin{equation}
\begin{aligned}
\mathcal L_{\mathrm{traj}}=\frac1K\sum_{t}\Big[&\big\langle\|\hat{\mathbf r}_{i,t}-\mathbf r_{i,t}\|_1\big\rangle_i\\
&+\lambda_v\big\langle\|\Delta\hat{\mathbf r}_{i,t}-\Delta\mathbf r_{i,t}\|_1\big\rangle_i\\
&+\lambda_e\big\langle\|\hat{\mathbf r}_{ij,t}-\mathbf r_{ij,t}\|_1\big\rangle_{(i,j)\in\mathcal E}\Big],
\end{aligned}
\label{eq:supp_traj}
\end{equation}
where the sum runs over the $K$ rollout steps and $\langle\cdot\rangle$ is a mean over points or edges.

\noindent\textbf{Free-rollout terms.}
Both terms use free rollouts that receive no ground truth after their start.
$\mathcal L_{\mathrm{stop}}$ is the squared excess of the per-step displacement over a tolerance at the end of a rollout with the body frozen.
For $\mathcal L_{\mathrm{ret}}$, the rollout starts from a static ground-truth sample whose loose points are pushed away at random; the loss is the L1 distance of its end to the ground-truth shape of that sample.

\noindent\textbf{Wind data.}
The wind clips are generated monocular videos of clothed people in wind, annotated per frame with a wind direction and a relative strength, the unit of the wind strengths in Table~\ref{tab:s_frozen}.
The reference trajectories are point tracks lifted to 3D with monocular depth.
The interface is trained on these clips with the base dynamics and the generator frozen (Eq.~(7) of the main paper).

\section{Evaluation Details}
\label{app:eval}

\noindent\textbf{Rollout.}
For every test sequence, the state is rolled out freely from the initial state over the whole sequence, without resets and without ground-truth states: every state after $\mathbf s_0$ is the transition's own prediction.
The initial state $\mathbf s_0$ is the reference shape at rest relative to the body, as in Sec.~3.6 of the main paper.
DynaAvatar is run from its released model at the frame stride it was trained with, and LHM++ is evaluated on its neural-rendering output.

\noindent\textbf{Metrics.}
IoU and Boundary IoU~\cite{cheng2021boundary} are computed on the binarized silhouettes and the garment motion error on the garment masks (Sec.~\ref{sec:s_cmp}), at the native resolution; PSNR, SSIM~\cite{wang2004ssim}, LPIPS~\cite{zhang2018unreasonable} and DISTS~\cite{ding2022dists} on the full white-background images.
The image metrics are averaged over the frames of a sequence and then over sequences.

\noindent\textbf{Stop test (Sec.~\ref{sec:s_stop}).}
All methods receive the same sequence up to a stop frame $t_0$, after which the pose of $t_0$ is repeated.

\noindent\textbf{Ablation protocols.}
The state input is removed from the same generator at evaluation.
Except for ``w/o interface'', each ablated wind interface and each ablated transition is trained without the respective component.
For Table~2(c), the body is held still and a constant wind is applied; \emph{Tight} is the mean displacement of the tightly fitting points and \emph{Loose} the mean downwind displacement of the loose points.
For Table~2(d), \emph{Offset} is the median distance of the loose points from the reference shape 4\,s after the stop, and \emph{Settling} is the time after the stop from which their median speed stays below 0.5\,mm per step.

\end{document}